\documentclass[lettersize,journal]{IEEEtran}
\usepackage{amsmath,amsfonts}
\usepackage{algorithmic}
\usepackage{algorithm}
\usepackage{array}
\usepackage[caption=false,font=normalsize,labelfont=sf,textfont=sf]{subfig}
\usepackage{textcomp}
\usepackage{stfloats}
\usepackage{amssymb}
\usepackage{enumitem}
\usepackage{makecell}
\usepackage{diagbox}
\usepackage{url}
\usepackage{bm}
\usepackage{verbatim}
\usepackage{graphicx}
\usepackage{multirow}
\usepackage{booktabs}
\usepackage[table]{xcolor} 
\usepackage{cite}
\usepackage[colorlinks=true,
            linkcolor=blue,
            citecolor=blue,
            urlcolor=blue]{hyperref}
            
\usepackage{cleveref}
\usepackage{pifont}
\usepackage{threeparttable}
\newcommand{\cmark}{\ding{51}} 
\newcommand{\xmark}{\ding{55}} 

\begin{document}

\title{What Makes a Watermark Survive? Understanding Robust Image Watermarking through Representation Margins}

\author{Chengguo Zhang, Ping Ping, Zhiying Zhu, Ke Xu, Laijin Meng
\thanks{This work was supported in part by Natural Science Foundation of Jiangsu Province (G rants No BK20260200912) and National Natural Science Foundation of China 62402182, 61902110.}
\thanks{Chengguo Zhang, Ping Ping, and Zhiying Zhu are with the College of Computer Science and Software Engineering, Hohai University, Nanjing 210098, China. (E-mail: zhchguo335@163.com; pingpingnjust@163.com; zyzhu@hhu.edu.cn)}
\thanks{Ke Xu and Laijin Meng are with the School of Computer Science, Shanghai Jiao Tong University, Shanghai, 200240, China. (E-mail: l13025816@sjtu.edu.cn; menglaijin@sjtu.edu.cn)}
}

\markboth{Journal of \LaTeX\ Class Files,~Vol.~14, No.~8, August~2021}%
{Shell \MakeLowercase{\textit{et al.}}: A Sample Article Using IEEEtran.cls for IEEE Journals}

\IEEEpubid{0000--0000/00\$00.00~\copyright~2021 IEEE}

\maketitle

\begin{abstract}
Advances in generative models have driven increasing industry adoption of post-hoc robust image watermarking. Existing methods typically learn robustness through end-to-end training with noise layers. Despite its effectiveness, this paradigm faces three challenges that constrain further progress: deficiency of generalization, lack of interpretability, and neglect of vulnerable bits. To address these challenges, we propose a margin-guided watermarking method. First, we formulate bit decoding as binary classification and selectively reinforce weak bits near decision boundaries, improving robustness to unseen attacks without relying on predefined noise layers. Second, we relate bit-wise margins to decoding stability and theoretically explain when reinforcement improves these margins, providing an interpretable account of watermark robustness. Third, we reinforce the least reliable bits to improve message recovery and prioritize message accuracy over average bit accuracy, emphasizing the practical need for exact identifier recovery. Experiments on three diverse datasets demonstrate strong message-level robustness with a 256-bit effective watermark length under unseen valuemetric and geometric attacks, highlighting generalization without noise-layer training. Moreover, our margin-guided principle improves seven widely used watermarking baselines without retraining their models, demonstrating its transferability. Beyond robustness, our training-free method requires neither pretrained checkpoints nor GPU acceleration, facilitating practical edge deployment.
Code is available at https://github.com/charles335cs/WaterMargin
\end{abstract}

\begin{IEEEkeywords}
Image watermarking, Copyright protection, Robustness, Generalization, Transferability.
\end{IEEEkeywords}

\section{introduction}
\label{sec:introduction}
The rapid growth of generative models has intensified the need for copyright protection and content authentication \cite{EXIF} \cite{CDI} \cite{liu2025harnessing} \cite{StableGuard} \cite{yang2024gaussian}. To address these needs, invisible image watermarking offers a practical means of embedding ownership or identity information while preserving perceptual quality.

However, watermarked images are inevitably subjected to various distortions during distribution, which may compromise the integrity of the embedded information. Consequently, a reliable image watermarking system is expected to simultaneously satisfy three key requirements: visual imperceptibility, robustness against distortions, and sufficient capacity for embedding. Balancing these requirements remains a central challenge for responsible generative media.

Since the introduction of HiDDeN\cite{zhu2018hidden}, robust image watermarking methods have increasingly adopted an end-to-end learning paradigm \cite{jia2021mbrs,wengrowski2019rivagan,maskwm,fernandez2024video,sander2025watermark}, in which a dedicated noise layer simulates potential distortions to improve the robustness of message recovery against such distortions.

\begin{figure}[t]
\centering
\includegraphics[width=\columnwidth]{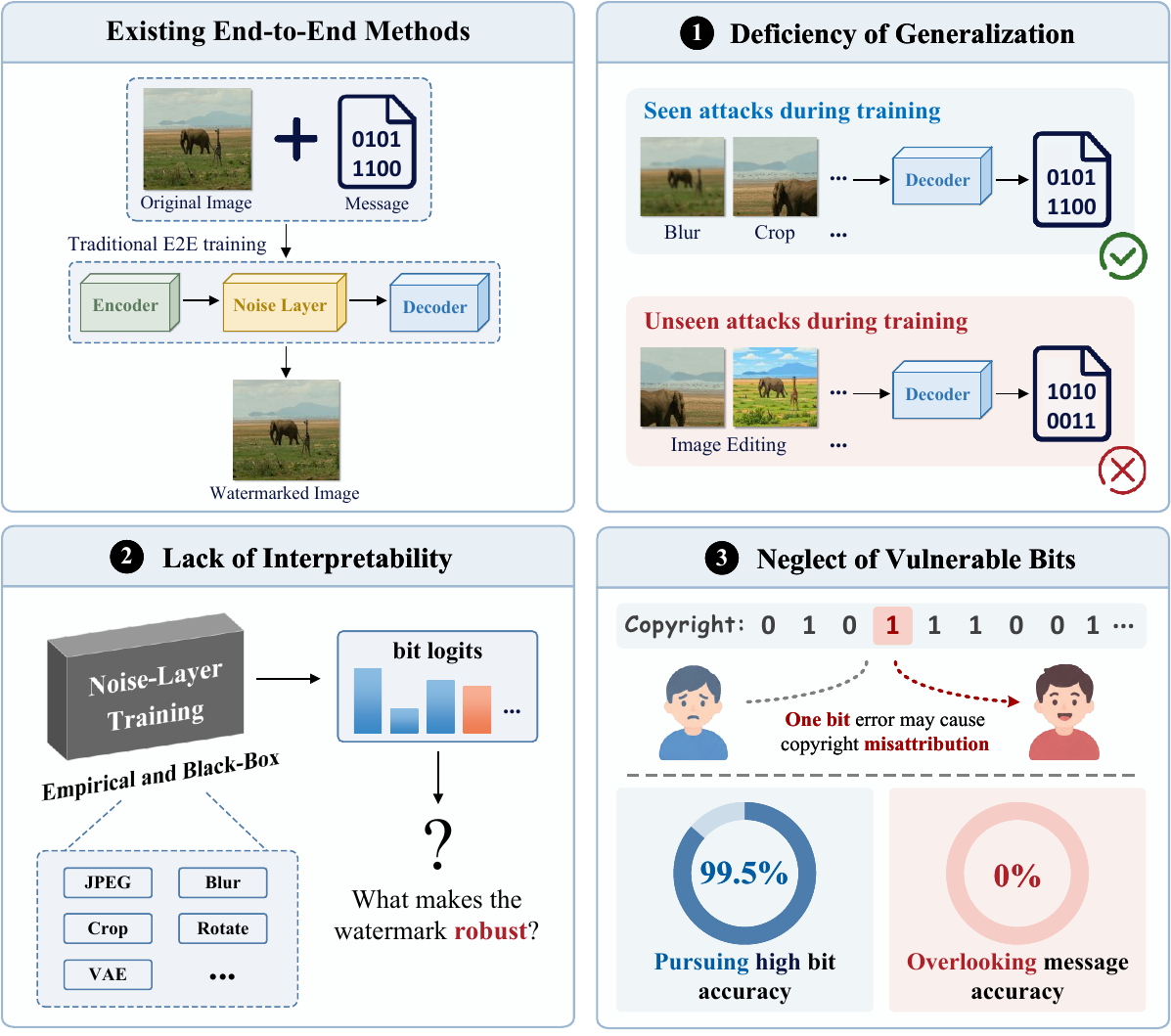}
\caption{Limitations of existing end-to-end watermarking: deficiency of generalization, lack of interpretability, and neglect of vulnerable bits.}
\label{motivation}
\end{figure}

However, the robustness achieved by such methods remains largely empirical with three limitations illustrated in Fig. \ref{motivation}. \ding{182} Deficiency of generalization: Since simulated distortions expose the model only to a predefined set of attacks during training, the learned robustness tends to overfit to seen distortions and may degrade under unseen distortions. \ding{183} Lack of interpretability: although such training improves decoding performance under certain attacks, it offers little insight into what properties of the decoder representations give rise to this robustness. \ding{184} Neglect of vulnerable bits: existing methods primarily optimize a global decoding objective to ensure overall watermark recovery, without explicitly accounting for individual message bits that remain unreliable.

\IEEEpubidadjcol

The third issue is particularly critical in large-scale deployment, where densely assigned identifiers may differ by only a few bits. Consequently, even a single bit error can invalidate an identifier or misattribute it to another user. Therefore, the average bit accuracy provides an incomplete measure of practical reliability. This motivates us to examine the reliability of individual bit decisions rather than average accuracy alone, particularly those that are currently correct but remain vulnerable to distortion.

To understand what makes individual bit decisions vulnerable, we formulate bit recovery as a binary classification problem. A correctly decoded bit may still be vulnerable when its score lies close to the decision boundary, whereas a larger margin allows greater adverse score shifts before the decision changes. This perspective provides an interpretable view of watermark robustness beyond binary decoding correctness.

Building on this formulation, we introduce the watermark margin to characterize bit-wise decision reliability. Rather than focusing solely on average decoding performance, we emphasize strengthening the lower tail of bit margins for reliable message recovery. We instantiate this principle through margin-guided watermark embedding, selectively allocating additional carriers to vulnerable bits.

Beyond robustness, practical deployment also remains challenging. Learning-based watermarking require neural models and checkpoints, imposing considerable computational and storage overhead on edge devices. Although recent lightweight approaches reduce these costs \cite{Lightweightmark}, they still require pretrained weights during deployment. Traditional methods are easier to deploy but often less robust to diverse distortions. Accordingly, our training-free method bridges this gap by providing strong robustness without incurring huge computational overhead, making it suitable for practical deployment.

Crucially, this margin formulation is not restricted to a specific watermarking architecture. Any decoder that provides bit-wise logits can expose the corresponding margin information. Therefore, it can be transferred to independently trained watermark decoders to identify vulnerable bits and guide the reinforcement, without retraining the model.

Our contributions are as follows:
\begin{itemize}
    \item \textbf{Discovery:} We identify that message recovery failures are closely associated with low-margin bit decisions, revealing why high average bit accuracy alone does not ensure reliable message recovery.

    \item \textbf{Theory:} We formulate bit-wise representation margins to derive sufficient conditions for decoding stability and margin improvement through reinforcement, providing an interpretable account of watermark robustness.

    \item \textbf{Practice:} We propose a training-free image watermarking method that selectively reinforces vulnerable bits based on their decision margins, improving decoding stability without relying on predefined noise layers.

    \item \textbf{Transferability:} We demonstrate the transferability of margin-guided reinforcement across seven pretrained watermarking baselines, improving their robustness by optimizing watermarked images without retraining.
\end{itemize}

The rest of this paper is organized as follows. Section \ref{sec:relatedworks} reviews related work relevant to this study. Section \ref{sec:method} presents the proposed method and provides the theoretical analysis. Section \ref{sec:experiments} reports the experimental results. Finally, Section \ref{sec:conclusion} concludes the paper.

\section{related work}
\label{sec:relatedworks}

\subsection{Robust Image Watermarking}
Invisible image watermarking embeds imperceptible information into images for copyright protection and content authentication. Since watermarked images may undergo various distortions during distribution, robust recovery has been a central objective. Classical approaches include spread-spectrum embedding \cite{cox1997secure}, quantization index modulation \cite{chen2001quantization}, and template-based synchronization \cite{pereira2000robust}, which establish important foundations for robust watermarking.

Following the work of HiDDeN\cite{zhu2018hidden}, most deep watermarking methods adopt an end-to-end (E2E) architecture. Robustness is commonly learned by exposing watermarked images to simulated distortions through a dedicated noise layer during training. For valuemetric attacks, existing methods improve robustness by incorporating differentiable or mixed distortion modeling to make decoding invariant to pixel-level distortions \cite{jia2021mbrs} \cite{bui2023trustmark} \cite{DRRW} \cite{qiu2026orthomark}. For geometric attacks, prior works address spatial misalignment via geometric augmentation or synchronization mechanisms\cite{geo1} \cite{geo2} \cite{must} \cite{WOFA} \cite{qishuren}. For physical attacks, existing methods model real-world imaging channels to improve robustness during capture and transmission \cite{tancik2020stegastamp}  \cite{zhangyushu} \cite{screen-qinchuan} \cite{screen} \cite{RoPaSS}. For generative editing attacks, recent methods enhance robustness to image editing through attack simulation and diffusion priors\cite{hu2024robust} \cite{lu2024VINE} \cite{zhang2024editguard} \cite{zhang2025omniguard} \cite{TAG-WM}.

Despite strong robustness to specific attacks, distortion-aware training still faces three inherent limitations: poor generalization to unseen distortions, limited interpretability of learned robustness, and insufficient attention to vulnerable bits that drive message-level failures. These limitations motivate a more interpretable and generalizable view of watermark robustness beyond predefined distortion modeling.

\subsection{Robustness Metrics for Image Watermarking}
The robustness of image watermarking methods is commonly evaluated using bit accuracy (Bit Acc), or equivalently bit error rate (BER), which quantifies the average correctness of decoded bits under various distortions. Let the correctness of the $k$-th decoded bit be $c_k$. Bit accuracy is computed as
\begin{equation}
\mathrm{Bit\ Acc} = \frac{1}{B}\sum_{k=1}^{B} c_k
\end{equation}
As an average over individual bits, Bit Acc provides an overall measure of decoding performance, but does not indicate whether the complete watermark message is correctly recovered. This limitation is particularly important for attribution, where the embedded message often serves as a user or content identifier and even a single bit error may invalidate the recovered identity. To capture message-level reliability, message accuracy (Msg Acc) can instead be defined as
\begin{equation}
\mathrm{Msg\ Acc} = \prod_{k=1}^{B} c_k
\end{equation}
Unlike Bit Acc, Msg Acc requires all bits to be decoded correctly, providing a stricter measure of robustness for attribution. Consequently, high Bit Acc does not necessarily imply reliable message recovery: under attack, even a single bit error reduces Msg Acc to zero. This discrepancy reveals that vulnerable bits can dominate message-level failures while remaining obscured by aggregate metrics.

\section{methodology}
\label{sec:method}
This section turns the weakest-bit observation into a formal margin view of watermark robustness. In our setting, the embedded bits are not raw information bits but coded bits obtained after CRC appending and convolutional encoding.

\begin{figure*}[t]
\centering
\includegraphics[width=\textwidth]{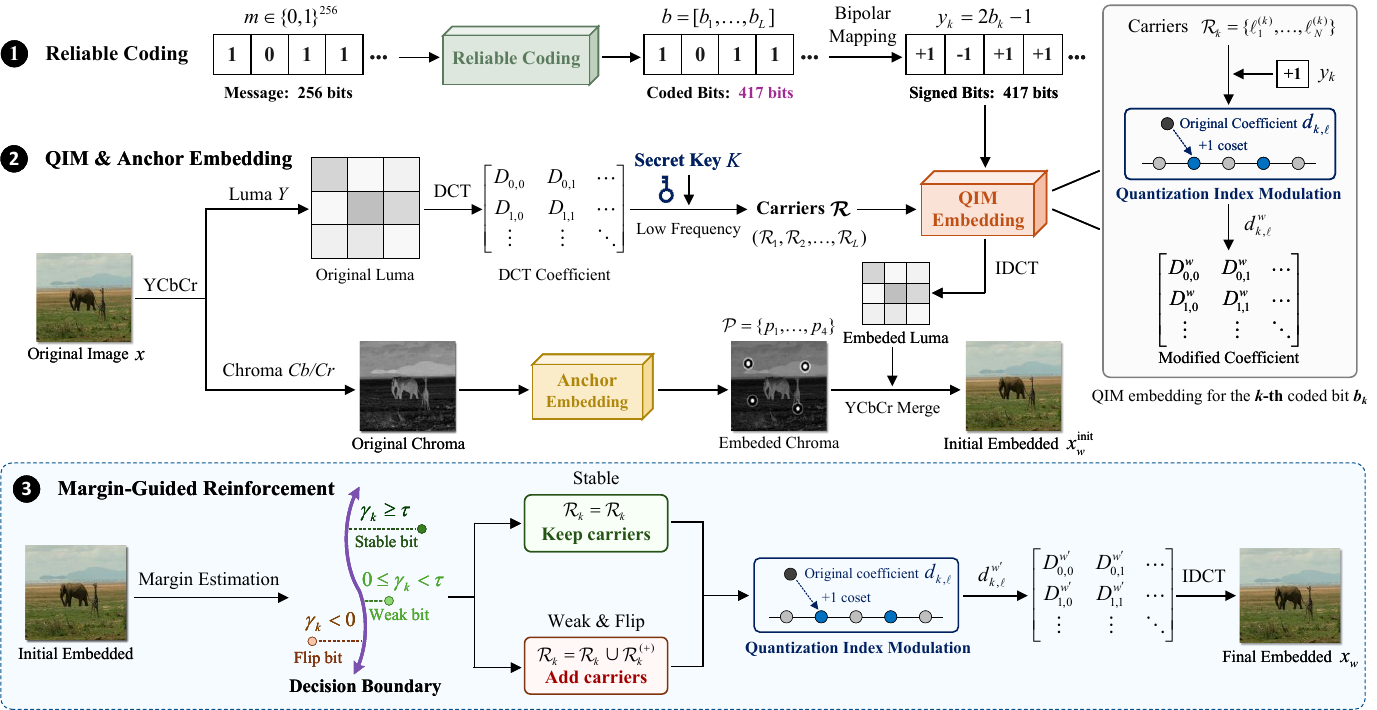}
\caption{Overview of the margin-guided embedding algorithm. A $256$-bit message is encoded into $417$ bits using CRC and ECC for QIM embedding in luminance DCT carriers. Chrominance anchors enable geometric synchronization. Decoding the initial watermarked image yields bit-wise margins that guide additional carrier allocation only to weak and flipped bits.}
\label{embedding}
\end{figure*}

\subsection{Bit-wise Representation Margin}
We first analyze watermark robustness at the bit level. Let $b=[b_1,\ldots,b_L]\in\{0,1\}^L$ denote a binary bit sequence, and let $y_k=2b_k-1\in\{-1,+1\}$ denote its bipolar representation of the $k$-th bit. Given an input image $x$, the decoder outputs a soft score $s_k(x)\in\mathbb{R}$ for each bit, whose sign determines the decoding result. Thus, $s_k(x)=0$ serves as the decision boundary for the $k$-th bit.

\noindent\textbf{Definition 1} (Bit-wise Representation Margin).
We define the representation margin of the $k$-th bit as
\begin{equation}
    \gamma_k(x)
    =
    y_k \cdot s_k(x)
\end{equation}
A positive margin indicates correct decoding, whereas a negative margin indicates that the bit has crossed its decision boundary.
The magnitude of the margin further measures the remaining tolerance before the bit decision changes.

We next characterize how distortion affects this margin. Let $x_w$ denote a watermarked image and $\tilde{x}_T=T(x_w)$ its distorted version under attack $T$. We define the representation shift induced by this attack as
\begin{equation}
    \Delta_{k,T}
    =
    \left|
    s_k(\tilde{x}_T)
    -
    s_k(x_w)
    \right|
\end{equation}
\textbf{Proposition 1} (Bit Stability).
If the clean representation margin $\gamma_k(x_w)$ satisfies
\begin{equation}
    \gamma_k(x_w) > \Delta_{k,T}
\end{equation}
then the $k$-th bit remains correctly decoded after attack $T$.

Under this condition, the representation shift induced by attack is insufficient to push the bit across its decision boundary. Therefore, a larger $\gamma_k(x_w)$ provides greater tolerance to perturbations before the decoding decision is reversed.

Proposition 1 suggests that bits with smaller margins are more susceptible to distortion. This motivates us to identify the weakest bit within the bit sequence.

\noindent\textbf{Definition 2} (Weakest-bit Margin).
We define the weakest-bit margin to characterize the least reliable bit as
\begin{equation}
    \gamma_{\min}(x)
    =
    \min_{1\leq k\leq L}\gamma_k(x)
\end{equation}
The bit with the smallest margin has the least separation from its decision boundary and is therefore the most vulnerable to representation shifts.

Importantly, the weakest-bit margin directly characterizes the exact recovery of the binary sequence under consideration. Let $\hat b$ denote the bit sequence obtained by independently thresholding the decoder scores. Then,
\begin{equation}
\hat{b}=b
\quad \Longleftrightarrow \quad
\gamma_{\min}(x) > 0
\end{equation}
This relation shows that message-level robustness is governed by the least reliable bit decision rather than by the average margin alone. Therefore, improving the lower tail of bit-wise margins is essential for reliable message recovery.

\subsection{Margin-Guided Watermark Embedding}
Guided by the above analysis, we propose a margin-guided embedding strategy that adaptively allocates carriers according to bit-wise margins. Rather than uniformly increasing redundancy, the proposed method retains the original carrier allocation for stable bits and assigns additional carriers only to vulnerable bits. As illustrated in Fig.~\ref{embedding}, the embedding pipeline consists of three stages: reliable coding, QIM and anchor embedding, and margin-guided reinforcement.

\textbf{(a) Reliable Coding.}
To support high-capacity attribution, our method carries a $256$-bit effective message, providing an identifier space of $2^{256}$ distinct messages. To improve message reliability under distortions, we employ reliable coding that combines error detection with error correction. Specifically, given a message $m\in\{0,1\}^{256}$, we first append CRC bits and then apply a convolutional ECC, producing a coded sequence $b=[b_1,\ldots,b_L]\in\{0,1\}^{L}$ with $L=417$. The resulting coded bits are mapped to bipolar symbols $y_k=2b_k-1\in\{-1,+1\}$ for subsequent QIM embedding.

\textbf{(b) Base Carrier Construction.}
The luminance component is used for message embedding due to its favorable trade-off between perceptual quality and robustness. Given an original image $x$, we first transform it into the YCbCr color space and extract the luminance component. The luminance channel is then divided into non-overlapping blocks, and each block is transformed into the DCT domain. A subset of low-frequency DCT coefficients across these blocks is retained as candidate carriers. For each coded bit $b_k$, a secret key selects $N$ coefficient positions to form its base carrier set:
\begin{equation}
\mathcal{R}_k = \{\ell_1^{(k)}, \dots, \ell_{N}^{(k)}\},
\quad k=1,\dots,L
\end{equation}
where $\ell_r^{(k)}$ identifies the spatial block and frequency coordinate of the $r$-th carrier assigned to $b_k$. The corresponding DCT coefficients serve as the base carriers for the initial QIM embedding of signed bit $y_k$.

\textbf{(c) QIM and Anchor Embedding.}
Using the base carrier sets $\mathcal{R}_k$, each signed bit $y_k$ is embedded into the luminance component through quantization index modulation (QIM). Let $d_{\ell}$ denote the DCT coefficient at carrier position $\ell$. We define two interleaved quantization sets as
\begin{equation}
    \mathcal{Q}_{-1}
    =
    \left\{
    2n\delta \mid n\in\mathbb{Z}
    \right\},
    \quad
    \mathcal{Q}_{+1}
    =
    \left\{
    (2n+1)\delta \mid n\in\mathbb{Z}
    \right\}
\end{equation}
where $\delta$ determines the spacing between adjacent quantization centers. For each carrier $\ell\in\mathcal{R}_k$, its DCT coefficient is mapped to the nearest quantization point corresponding to $y_k$:
\begin{equation}
    d_{\ell}^{w}
    =
    \operatorname{arg\,min}_{q\in\mathcal{Q}_{y_k}}
    \left|d_{\ell}-q\right|,
    \quad
    \ell\in\mathcal{R}_k
\end{equation}
The quantization separation in QIM provides intrinsic tolerance to moderate coefficient perturbations caused by valuemetric distortions.

However, QIM alone cannot compensate for spatial misalignment caused by geometric distortions. We therefore embed anchor signals into the chrominance components to enable geometric synchronization. The anchor design follows four principles: spatially separated placement for reliable geometric estimation, asymmetric layouts for orientation identification, interior placement for crop robustness, and smooth embedding in chrominance components to minimize interference with the luminance component.

Following these principles, we specify four reference anchor positions in the original image.
\begin{equation}
    \mathcal{P}=\{p_1,\ldots,p_4\}
\end{equation}
where $p_i=(u_i,v_i)^\top$ denotes the coordinates of the $i$-th anchor. Anchor signals are embedded at these positions in the $C_b$ and $C_r$ components. The luminance is reconstructed from the modified DCT coefficients using IDCT, then combined with the chrominance components and converted to RGB to obtain the initial watermarked image $x_w^{\mathrm{init}}$.

During decoding, the detected anchor positions are matched to $\mathcal{P}$ to estimate geometric transformations and align the received image before message extraction.

\textbf{(d) Margin-Guided Reinforcement.}
The initial watermarked image $x_w^{\mathrm{init}}$ is then preliminarily decoded to identify unreliable bit decisions based on their margins. Specifically, the DCT coefficients at the base carrier positions are re-extracted from $x_w^{\mathrm{init}}$ and used to compute the corresponding QIM scores. For a carrier $\ell\in\mathcal{R}_k$, we define its QIM score as
\begin{equation}
    r_{\ell}(x_w^{\mathrm{init}})
    =
    -\cos\left(
    \frac{\pi d_{\ell}(x_w^{\mathrm{init}})}{\delta}
    \right)
\label{QIM}
\end{equation}
where $d_{\ell}(x_w^{\mathrm{init}})$ denotes the DCT coefficient extracted at carrier position $\ell$, and $\delta$ is the QIM spacing defined above. The score approaches $-1$ and $+1$ near the quantization centers associated with bits $0$ and $1$, respectively.

The individual carrier scores are summed to obtain the decoding score of the $k$-th coded bit:
\begin{equation}
    s_k(x_w^{\mathrm{init}})
    =
    \sum_{\ell\in\mathcal{R}_k}
    r_{\ell}(x_w^{\mathrm{init}})
\end{equation}
Following Definition 1, its initial bit-wise margin is given by
\begin{equation}
    \gamma_k^{\mathrm{init}}
    \triangleq
    \gamma_k(x_w^{\mathrm{init}})
    =
    y_k \cdot s_k(x_w^{\mathrm{init}}),
    \quad
    y_k=2b_k-1
\end{equation}
Given a margin threshold $\tau>0$, we categorize each coded bit according to its initial margin:
\begin{equation}
\operatorname{status}(b_k)=
\begin{cases}
\mathrm{stable},  & \gamma_k^{\mathrm{init}}\ge\tau,\\
\mathrm{weak},    & 0\le\gamma_k^{\mathrm{init}}<\tau,\\
\mathrm{flipped}, & \gamma_k^{\mathrm{init}}<0.
\end{cases}
\end{equation}
The threshold $\tau$ is determined once on the validation set of only 50 images and remains fixed during testing.

Specifically, we evaluate candidate thresholds on a validation set under two representative distortions, JPEG compression and cropping, and select $\tau$ by balancing robustness and visual quality. This procedure yields $\tau=1.95$. At inference time, the selected threshold is applied directly, without requiring additional attack simulation. Attacks not involved in threshold selection are treated as unseen distortions to evaluate the generalization of our method.

Stable bits are correctly decoded with sufficient margins, whereas weak bits remain correct but have limited tolerance to further perturbations. Flipped bits have already crossed the decision boundary and are decoded incorrectly.

Accordingly, we define the vulnerable bit set as
\begin{equation}
    \mathcal{V}
    =
    \left\{
    k \mid \gamma_k^{\mathrm{init}} < \tau
    \right\}
\end{equation}
which includes both weak and flipped bits. For each $k\in\mathcal{V}$, one additional carrier $\mathcal{R}_k^{+}$ is assigned, whose position is deterministically selected by the secret key $K$.
\begin{equation}
    \mathcal{R}_k
    =
    \mathcal{R}_k
    \cup
    \mathcal{R}_k^{+},
    \quad
    k\in\mathcal{V}
\end{equation}
The weak and flipped bits are reinforced by embedding them over the augmented carrier sets using the same QIM rule, while stable bits retain their original carrier allocation. This margin-guided allocation concentrates additional embedding redundancy on vulnerable decisions.

By selectively reinforcing vulnerable bits, our method strengthens the lower tail of bit margins without unnecessarily modifying stable bits. Finally, the modified luminance and chrominance components are transformed back to the RGB domain to obtain the final watermarked image $x_w$.

\begin{figure*}[t]
\centering
\includegraphics[width=\textwidth]{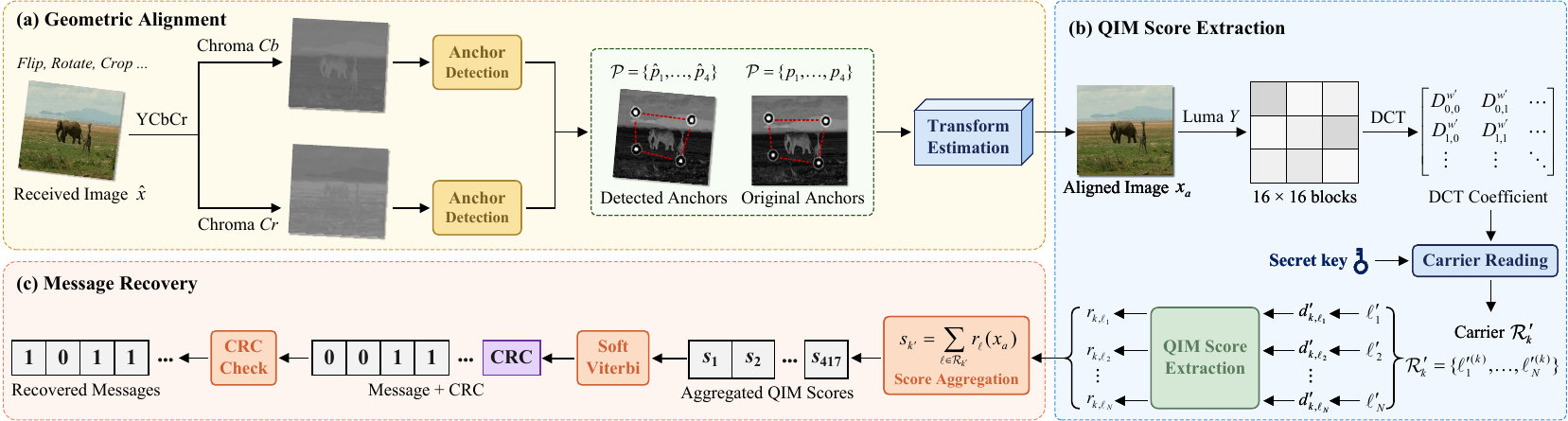}
\caption{Overview of the anchor-guided watermark decoding. Detected chrominance anchors are matched to predefined anchor positions for geometric alignment. Using the secret key, QIM scores are extracted from the aligned luminance DCT carriers and aggregated for soft-decision Viterbi decoding. The recovered $256$-bit message is accepted only if the CRC check passes.}
\label{decoding}
\end{figure*}

\subsection{Anchor-Guided Watermark Decoding}
Our method enhances robustness through the embedding design without relying on noise-layer training. The decoding process combines anchor-based geometric alignment, QIM score extraction, and convolutional ECC decoding to recover the message from a potentially distorted image.

\textbf{(a) Anchor-Based Geometric Alignment.} Geometric distortions can disrupt the spatial correspondence of the embedding carriers. Therefore, we align the received image before message extraction. Given a received image $\hat{x}$, we convert it to the YCbCr color space and detect the embedded anchors in the chrominance components $Cb$ and $Cr$.

The detected anchor positions $\hat{\mathcal{P}}=\{\hat{p}_1,\ldots,\hat{p}_4\}$ are matched to the predefined reference positions in $\mathcal{P}$. We estimate the geometric transformation from the reference positions to the detected positions by minimizing their squared positional errors:
\begin{equation}
    \hat{T}
    =
    \operatorname{arg\,min}_{T}
    \sum_{i=1}^{4}
    \left\|T(p_i)-\hat{p}_i\right\|_2^2
\end{equation}
The received image is then aligned using the inverse coordinate mapping $\hat{T}^{-1}$, yielding the aligned image $x_a$ for subsequent QIM score extraction.

\textbf{(b) QIM Score Extraction.} After geometric alignment, we extract the luminance component of $x_a$ and apply the same block partitioning and DCT used during embedding. Given the shared secret key $K$, the decoder recovers both the base carrier positions and the reinforcement carrier position for each coded bit. Let $\mathcal{R}'_k$ denote the carrier set used to recover the $k$-th coded bit. For each carrier $\ell\in\mathcal{R}_k'$, we compute its QIM score on the aligned image $x_a$ using Eq. \ref{QIM}.

The individual carrier scores are summed to obtain the soft decoding score of the $k$-th coded bit:
\begin{equation}
    s_k'
    =
    \sum_{\ell\in\mathcal{R}_k'}
    r_{\ell}(x_a)
\end{equation}
Positive and negative scores favor signed bits $+1$ and $-1$, respectively, corresponding to coded bits $1$ and $0$.

\textbf{(c) Message Recovery.}
The $L=417$ aggregated scores are fed to a soft-decision Viterbi decoder for the convolutional ECC, preserving reliability information without first converting the scores into hard bit decisions. The decoder outputs a candidate $256$-bit message $\hat{m}$ and its CRC bits, with the message accepted only if the CRC check passes.

\subsection{Provable Robustness Improvement}
Conventional end-to-end watermarking typically relies on noise-layer training, with robustness assessed empirically and limited insight into bit-wise stability. In contrast, we theoretically demonstrate how margin-guided carrier reinforcement can improve bit margins and decoding robustness.

Consider a reinforced bit $b_k$. Let $\gamma_k^{\mathrm{before}}$ and $\gamma_k^{\mathrm{after}}$ denote its margins before and after reinforcement, evaluated under the same attack conditions using summed carrier scores. We assume that the carrier positions are correctly recovered after geometric alignment.

Each additional carrier is quantized to a target center $q_{\ell}\in\mathcal{Q}_{y_k}$. After distortion and alignment, its extracted coefficient is $d_{\ell}(x_a)=q_{\ell}+e_{\ell}$, where $e_{\ell}$ denotes the combined coefficient deviation. From the QIM score definition
\begin{equation}
    y_k\cdot r_{\ell}(x_a)
    =
    \cos\left(\frac{\pi e_{\ell}}{\delta}\right)
\end{equation}
The signed score equals $1$ at the target center and decreases quadratically near this maximum:
\begin{equation}
\begin{aligned}
    0\leq 1-y_k\cdot r_{\ell}(x_a)
    &=
    2\sin^2\left(\frac{\pi e_{\ell}}{2\delta}\right)\leq
    \frac{\pi^2e_{\ell}^2}{2\delta^2}
\end{aligned}
\end{equation}
where the equality follows from $1-\cos t=2\sin^2(t/2)$, and the inequality follows from $|\sin t|\leq|t|$. Thus, additional carriers retain high signed scores when their coefficients remain close to the target quantization centers.

Let ${\gamma}_k^{+}$ denote the total signed score of the $K_k^{+}$ additional carriers, which are disjoint from the base carriers. Assuming no reduction in the base carriers' total signed score, summing the preceding bound gives
\begin{equation}
    \gamma_k^{\mathrm{after}}-\gamma_k^{\mathrm{before}} \geq \gamma_k^{+} \geq K_k^{+}-\frac{\pi^2}{2\delta^2}\sum_{\ell\in\mathcal{R}_k^{+}}e_\ell^2
\end{equation}
Therefore, a positive total signed score from the additional carriers guarantees a margin increase. For a flipped bit, correct decoding is ensured if $\gamma_k^{\mathrm{before}}+\gamma_k^{+}>0$.

This analysis directly relates the margin gain to the number of additional carriers and their coefficient deviations, explaining how reinforcement can improve vulnerable bit decisions without increasing the QIM spacing.

\section{experiments}
\label{sec:experiments}

\subsection{Experimental Setup}

\textbf{Implementation details.}
Our training-free method is evaluated on COCO \cite{coco}, DIV2K \cite{DIV2K}, and DiffusionDB \cite{wang2023diffusiondb} datasets to assess watermarking performance on natural, high-resolution, and generated images, respectively.

The watermark length is set to $256$ bits per image. Each message is protected by a $16$-bit CRC and a rate-$2/3$ convolutional ECC, with the adopted configuration producing $L=417$ coded bits. Embedding operates on non-overlapping $8\times8$ luminance DCT blocks, with QIM spacing $\delta=40$ and $N=2$ initial carriers per coded bit.

\textbf{Baselines and metrics.}
We compare our method with eight baselines: DWTDCT \cite{al2007DWTDCT}, StegaStamp \cite{tancik2020stegastamp}, MBRS \cite{jia2021mbrs}, Robust-Wide \cite{hu2024robust}, SepMark \cite{wu2023sepmark}, TrustMark \cite{bui2023trustmark}, VideoSeal \cite{fernandez2024video}, and VINE \cite{lu2024VINE}. For all learning-based baselines, we use the officially released pretrained checkpoints.

We evaluate performance using two groups of metrics. For image quality, PSNR, SSIM, LPIPS, and CLIP score are reported. For robustness, in addition to the conventional bit accuracy, we report message accuracy and worst-case message accuracy. Message accuracy measures the proportion of messages recovered without any bit errors, complementing the average decoding performance captured by bit accuracy. Worst-case message accuracy is defined as the minimum message accuracy across the evaluated attacks.

\begin{table*}[t]
\centering
\small
\caption{visual quality comparison of watermarking methods on
coco 2017, div2k, and diffusiondb.}
\label{visual_quality}
\setlength{\tabcolsep}{1.2mm}
\def\arraystretch{1.1}
\resizebox{\textwidth}{!}{
\begin{threeparttable}
\begin{tabular}{cc|cccc|cccc|cccc}
\toprule
\multirow{2}{*}{Method} & \multirow{2}{*}{Length} & \multicolumn{4}{c|}{COCO 2017} & \multicolumn{4}{c|}{DIV2K} & \multicolumn{4}{c}{DiffusionDB} \\
\cmidrule(lr){3-6} \cmidrule(lr){7-10} \cmidrule(lr){11-14}
& & PSNR \small$\uparrow$ & SSIM \small$\uparrow$ & LPIPS \small$\downarrow$ & CLIP \small$\uparrow$
  & PSNR \small$\uparrow$ & SSIM \small$\uparrow$ & LPIPS \small$\downarrow$ & CLIP \small$\uparrow$
  & PSNR \small$\uparrow$ & SSIM \small$\uparrow$ & LPIPS \small$\downarrow$ & CLIP \small$\uparrow$ \\
\midrule
DWTDCT & 64
& 36.67 & 0.9648 & 0.0027 & 0.9830
& 38.66 & 0.9689 & 0.0028 & \underline{0.9992}
& 38.57 & 0.9661 & 0.0045 & 0.9845 \\
StegaStamp & 56/100\tnote{\textdagger}
& 28.88 & 0.9185 & 0.0400 & 0.9702
& 27.95 & 0.9307 & 0.0427 & 0.9774
& 28.92 & 0.9146 & 0.0450 & 0.9644 \\
MBRS & 256
& 35.42 & 0.9683 & 0.0191 & 0.9913
& 38.02 & 0.9842 & 0.0085 & 0.9930
& 39.64 & 0.9814 & 0.0115 & 0.9892 \\
Robust-Wide & 64
& 41.53 & 0.9924 & 0.0035 & 0.9962
& 39.71 & 0.9936 & 0.0036 & 0.9982
& 42.03 & \underline{0.9928} & 0.0047 & 0.9960 \\
SepMark & 128
& 35.83 & 0.9719 & 0.0172 & 0.9865
& 34.60 & 0.9858 & 0.0137 & 0.9932
& 36.62 & 0.9742 & 0.0228 & 0.9868 \\
TrustMark & 100
& \underline{41.75} & \underline{0.9930} & \textbf{0.0009} & 0.9974
& \underline{40.99} & \underline{0.9943} & \textbf{0.0010} & 0.9987
& \underline{42.56} & 0.9921 & \textbf{0.0008} & \underline{0.9983} \\
VideoSeal & 256
& \textbf{44.29} & \textbf{0.9946} & \underline{0.0020} & \textbf{0.9982}
& \textbf{44.20} & \textbf{0.9951} & \underline{0.0014} & \textbf{0.9995}
& \textbf{45.12} & \textbf{0.9953} & \underline{0.0017} & \textbf{0.9989} \\
VINE & 100
& 35.72 & 0.9868 & 0.0074 & \underline{0.9980}
& 34.23 & 0.9900 & 0.0104 & 0.9975
& 35.96 & 0.9864 & 0.0077 & 0.9928 \\
\midrule
\rowcolor{gray!15}
Ours & 256/417\tnote{\textdagger}
& 37.23 & 0.9791 & 0.0291 & 0.9867
& 37.90 & 0.9903 & 0.0125 & 0.9910
& 37.11 & 0.9787 & 0.0324 & 0.9926 \\
\bottomrule
\end{tabular}
\begin{tablenotes}[flushleft]
    \footnotesize
    \item[] \hspace*{2em}\textsuperscript{\textdagger}\,
    Lengths are reported as \textbf{bits / total bits}
    after CRC and ECC: 256/417 for Ours and
    56/100 for StegaStamp.
\end{tablenotes}

\end{threeparttable}
}
\end{table*}

\begin{figure*}[t]
\centering
\includegraphics[width=\textwidth]{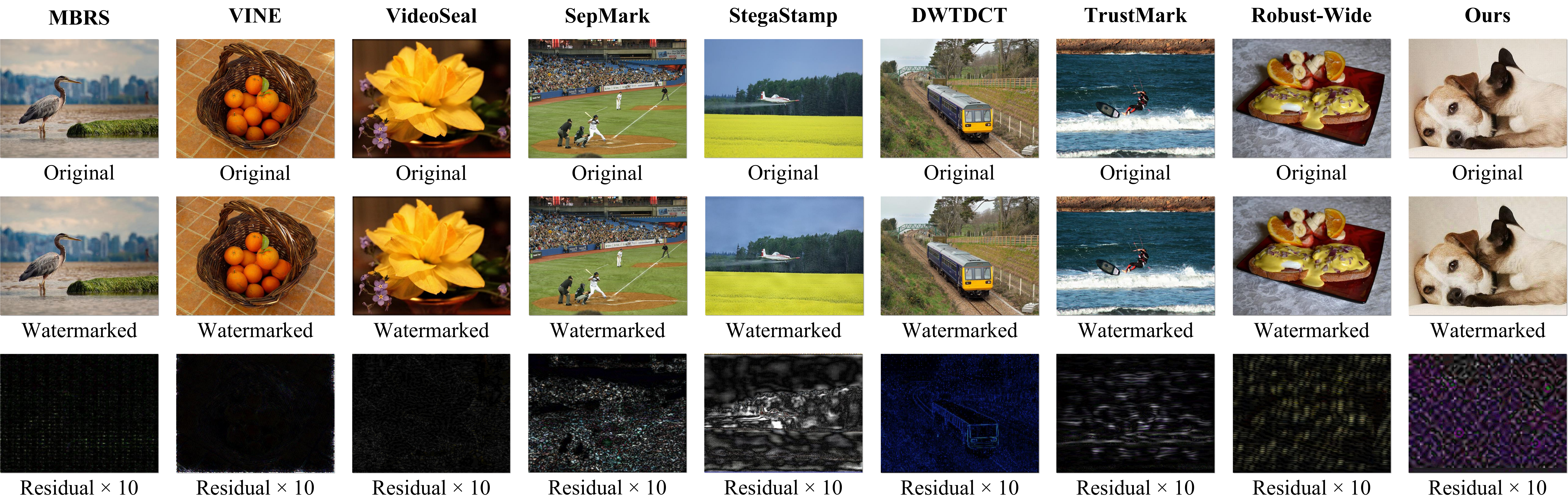}
\caption{Representative visual comparisons of different watermarking methods. The first and second rows show the original and watermarked images, respectively, while the third row visualizes the corresponding residuals amplified by $10\times$.
}
\label{visual_results}
\end{figure*}

\subsection{Comparison of Visual Quality}
Watermark capacity and visual quality typically involve a trade-off. Despite its high payload capacity, our method maintains strong visual fidelity, as shown in Table~\ref{visual_quality}. This behavior is consistent with our two design choices. First, QIM selects the nearest quantization point for each target symbol, limiting coefficient changes within the embedding constraint. Second, margin-guided reinforcement allocates additional carriers selectively, avoiding the unnecessary modifications introduced by uniformly reinforcing all bits.

Fig.~\ref{visual_results} further provides a qualitative comparison of the original and watermarked images, together with the residuals amplified by $10\times$. The watermarked images produced by our method remain visually close to their originals. Its amplified residual is more structured than those of several lower-capacity baselines, which is expected from the longer coded sequence and additional anchor embedding, yet the modifications remain difficult to perceive at the original scale.

However, visual quality improvements vary across metrics. our method outperforms MBRS in PSNR and SSIM but yields higher LPIPS, suggesting that gains in pixel-level and structural fidelity do not necessarily translate into better perceptual similarity. A plausible explanation is that fixed-spacing QIM constrains coefficient modifications without explicitly optimizing perceptual features. Moreover, coding redundancy, additional carriers, and chrominance anchors also contribute to the embedding cost. Notably, VideoSeal achieves better visual quality despite its similarly high capacity, likely owing to its low-amplitude residual embedding and JND attenuation. However, its robustness under several attacks is less competitive, as analyzed in the following subsection.

\begin{table*}[t]
\centering
\small
\setlength{\tabcolsep}{1.2mm}
\def\arraystretch{1.1}
\caption{average watermark robustness across three datasets (\%). results are averaged separately over seven valuemetric attacks and five geometric attacks.}
\label{tab:robustness}
\resizebox{\textwidth}{!}{
\begin{threeparttable}
\begin{tabular}{cc|cc|cc|cc|cc|cc|cc}
\toprule
\multirow[c]{3}{*}[-1ex]{Method}
& \multirow[c]{3}{*}[-1ex]{Length}
& \multicolumn{4}{c|}{COCO 2017}
& \multicolumn{4}{c|}{DIV2K}
& \multicolumn{4}{c}{DiffusionDB} \\
\cmidrule(lr){3-6} \cmidrule(lr){7-10} \cmidrule(lr){11-14}

& & \multicolumn{2}{c|}{Valuemetric}
  & \multicolumn{2}{c|}{Geometric}
  & \multicolumn{2}{c|}{Valuemetric}
  & \multicolumn{2}{c|}{Geometric}
  & \multicolumn{2}{c|}{Valuemetric}
  & \multicolumn{2}{c}{Geometric} \\
\cmidrule(lr){3-6} \cmidrule(lr){7-10} \cmidrule(lr){11-14}

& & Bit Acc. & Msg Acc. & Bit Acc. & Msg Acc.
  & Bit Acc. & Msg Acc. & Bit Acc. & Msg Acc.
  & Bit Acc. & Msg Acc. & Bit Acc. & Msg Acc. \\
\midrule

DWTDCT & 64
& 77.30 & 35.14 & 59.99 & 12.06
& 75.58 & 35.07 & 58.51 & 11.19
& 75.63 & 18.00 & 59.09 & 6.83 \\

StegaStamp & 56/100
& 99.85 & \textbf{99.78} & 75.97 & 42.40
& \textbf{99.90} & 96.22 & 75.46 & 40.78
& \underline{99.95} & \textbf{99.41} & 77.91 & 45.61 \\

MBRS & 256
& 94.19 & 54.40 & 60.13 & 19.60
& 94.38 & 62.86 & 60.32 & 18.41
& 95.86 & 63.43 & 62.26 & 19.07 \\

Robust-Wide & 64
& 99.87 & 97.11 & 59.14 & 20.02
& 99.88 & \underline{96.35} & 60.61 & 21.25
& \textbf{99.97} & \underline{98.86} & 60.87 & 20.43 \\

SepMark & 128
& \textbf{99.98} & 97.14 & 60.17 & 20.40
& 99.75 & 92.44 & 60.78 & 20.69
& 99.58 & 97.22 & 60.54 & 21.04 \\

TrustMark & 100
& 99.62 & 82.57 & 74.37 & \underline{49.11}
& 99.18 & 87.12 & 73.61 & \underline{47.67}
& 99.82 & 93.43 & 75.23 & \underline{51.11} \\

VideoSeal & 256
& 99.04 & 50.29 & \underline{88.11} & 36.33
& 98.10 & 21.02\tnote{\textdagger} & \underline{84.15} & 16.00\tnote{\textdagger}
& 98.48 & 50.47 & \underline{87.30} & 33.44 \\

VINE & 100
& \underline{98.97} & 97.44 & 61.56 & 20.96
& \underline{99.91} & 96.17 & 60.63 & 18.74
& 99.13 & 96.36 & 60.20 & 19.27 \\

\midrule
\rowcolor{gray!15}
Ours & 256/417
& 98.93 & \underline{98.09} & \textbf{99.50} & \textbf{86.43}
& 97.68 & \textbf{96.83} & \textbf{92.31} & \textbf{84.67}
& 99.10 & 98.22 & \textbf{93.69} & \textbf{85.08} \\

\bottomrule
\end{tabular}
\begin{tablenotes}[flushleft]
    \footnotesize
    \item[] \hspace*{2em}\textsuperscript{\textdagger}\,
    Msg Acc. on DIV2K is markedly lower than on the other datasets, and the underlying causes are analyzed later in the paper.
\end{tablenotes}

\end{threeparttable}
}
\end{table*}

\begin{figure*}[t]
\centering
\includegraphics[width=\textwidth]{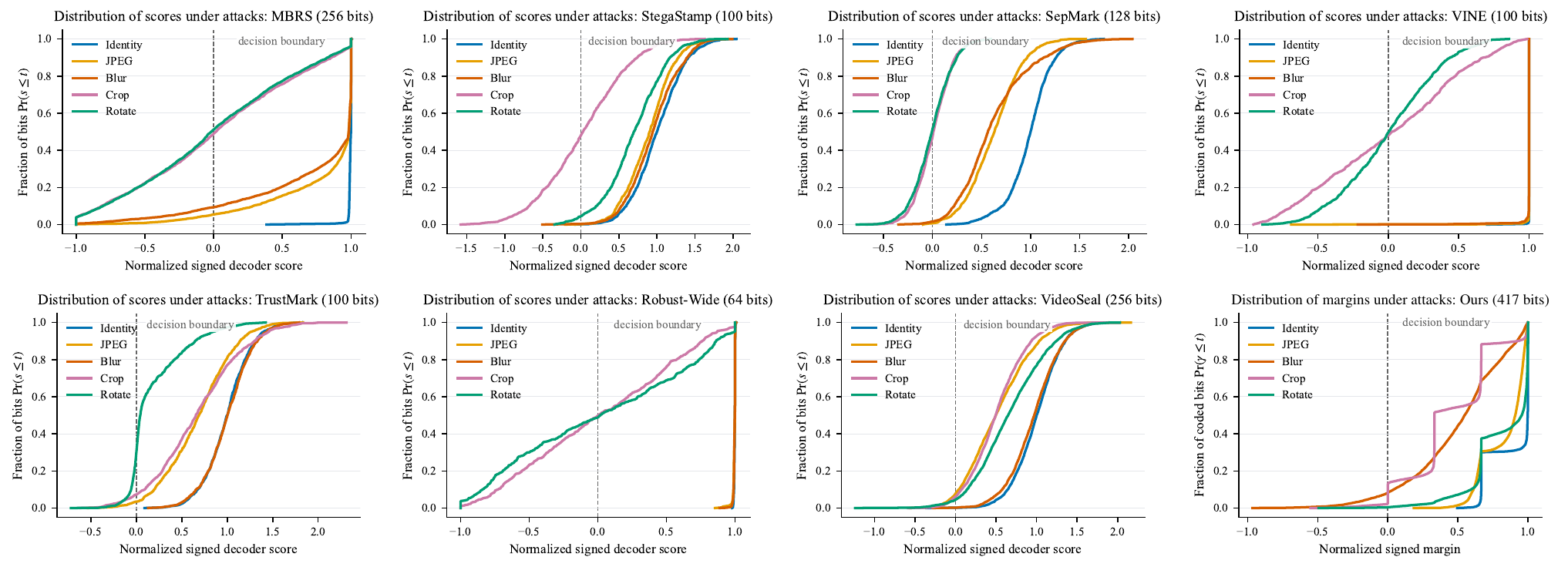}
\caption{Margin distributions across watermarking methods under representative attacks. Each panel shows the cumulative distribution of normalized signed decoder scores, or coded-bit margins for our method. The dashed line marks the decision boundary at zero, with negative values indicating bit flips.
}
\label{score_dis}
\end{figure*}

\begin{figure}[t]
\centering
\includegraphics[width=\columnwidth]{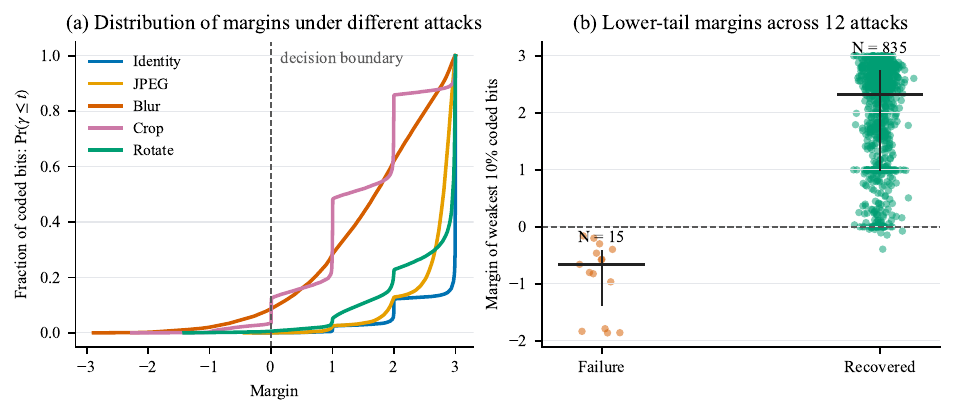}
\caption{Margin analysis under attacks.
(a) CDFs of coded-bit margins under representative attacks.
(b) Mean margin of the weakest $10\%$ coded bits for failed and recovered messages on a subset of test samples across 12 attacks.}
\label{margin-analysis}
\end{figure}

\subsection{Improvement in Message-Level Robustness}
Table~\ref{tab:robustness} reports the average bit accuracy and message accuracy over seven valuemetric attacks and five geometric attacks. It is worth noting that many baselines exhibit a substantial gap between these two metrics, indicating that high average bit accuracy can still conceal residual errors that invalidate the entire message. This effect is particularly evident for methods with longer messages, since exact message recovery becomes increasingly difficult as the message length grows.

Despite embedding the longest total bits among all compared methods, our method maintains consistently high bit accuracy and message accuracy under both attack categories, particularly under geometric attacks. This improvement mainly stems from the margin-guided reinforcement and the anchor-based geometric alignment. The former selectively assigns additional carriers to low-margin bits, reducing weakest-bit failures and improving exact message recovery. The latter estimates and compensates for geometric transformations, restoring carrier correspondence before QIM decoding.

Among the baseline results, StegaStamp warrants particular attention for its strong robustness to valuemetric attacks. However, it also employs BCH error correction and carries an effective payload of only $56$ bits, raising a natural question: how much of our robustness gain arises from error-correcting redundancy rather than the proposed embedding design? We therefore isolate the contribution of the convolutional ECC in the ablation study. Another notable observation is that VideoSeal remains competitive under valuemetric attacks on COCO and DiffusionDB, while its message accuracy drops markedly on DIV2K. A plausible explanation is its JND-based attenuation, which may weaken watermark in perceptually sensitive regions and leave a small subset of bits insufficiently protected. Such sparse errors have little impact on bit accuracy but can sharply reduce message accuracy for a $256$-bit message. Interestingly, VideoSeal achieves substantially higher bit accuracy than TrustMark under geometric attacks, yet yields lower message accuracy. This ranking reversal further demonstrates that average bit-level performance alone does not reliably characterize exact message recovery.

\subsection{Interpretable Robustness Analysis}
Beyond the quantitative evaluation above, we next provide an interpretable analysis of watermark robustness from the perspective of bit-wise decision margins.

\textbf{Robustness Analysis of Our Method.}
Fig.~\ref{margin-analysis}-a presents the cumulative distributions of bit margins under representative attacks, where the dashed vertical line denotes the decision boundary at zero. Without attacks, the margins remain well separated from the boundary, indicating reliable bit recovery. Attacks shift the lower tail toward zero and increase the likelihood of bit flips. JPEG mainly reduces positive margins without causing many boundary crossings, whereas blur, crop, and rotation produce heavier lower tails and push more bits close to or across the boundary. This margin analysis also explains why geometric attacks are typically more destructive than valuemetric distortions.

Fig.~\ref{margin-analysis}-b further compares, across 12 attacks, the average margin of the weakest $10\%$ bits in successfully recovered and failed messages. A message is considered successfully recovered only when all $256$ payload bits are correct. Failed messages exhibit markedly lower weakest-bit margins, often approaching or crossing the decision boundary, whereas recovered messages generally retain larger positive margins. This indicates that message-level failures are closely linked to the lower tail of the margin distribution.

\begin{table*}[t]
\centering
\caption{generalization to unseen attacks. \cmark~denotes an \textbf{unseen attack}, while \xmark~denotes the \textbf{seen attack} during robustness training. for our method, jpeg and crop are used only for threshold selection on the validation set, while all other attacks are unseen.}
\label{tab:unseen_generalization}
\small
\setlength{\tabcolsep}{1.2mm}
\def\arraystretch{1}

\resizebox{\textwidth}{!}{
\begin{tabular}{l|cccccccc|>{\columncolor{gray!15}}c}
\toprule
Attack
& \makecell{DWT-DCT\\
(64 bit)}
& \makecell{StegaStamp\\
(56 bit)}
& \makecell{MBRS\\
(256 bit)}
& \makecell{Robust-Wide\\
(64 bit)}
& \makecell{SepMark\\
(128 bit)}
& \makecell{TrustMark\\
(100 bit)}
& \makecell{VideoSeal\\
(256 bit)}
& \makecell{VINE\\
(100 bit)}
& \makecell{Ours\\
(256 bit)}
\\
\midrule

JPEG
& \cmark & \xmark & \xmark & \cmark & \xmark
& \xmark & \xmark & \xmark & \xmark
\\
Brightness
& \cmark & \xmark & \cmark & \cmark & \xmark
& \xmark & \xmark & \xmark & \cmark
\\
Contrast
& \cmark & \xmark & \cmark & \cmark & \xmark
& \xmark & \xmark & \xmark & \cmark
\\
Gaussian Noise
& \cmark & \xmark & \cmark & \cmark & \xmark
& \xmark & \cmark & \xmark & \cmark
\\
Salt \& Pepper
& \cmark & \cmark & \cmark & \cmark & \xmark
& \cmark & \cmark & \xmark & \cmark
\\
Gaussian Blur
& \cmark & \xmark & \cmark & \cmark & \xmark
& \xmark & \xmark & \xmark & \cmark
\\
Median Blur
& \cmark & \cmark & \cmark & \cmark & \xmark
& \xmark & \xmark & \cmark & \cmark
\\

\midrule
Horizontal Flip
& \cmark & \cmark & \cmark & \cmark & \cmark
& \xmark & \xmark & \cmark & \cmark
\\
Crop
& \cmark & \cmark & \cmark & \cmark & \cmark
& \xmark & \xmark & \cmark & \xmark
\\
Resize
& \cmark & \cmark & \cmark & \cmark & \xmark
& \xmark & \xmark & \cmark & \cmark
\\
Rotation
& \cmark & \cmark & \cmark & \cmark & \cmark
& \cmark & \xmark & \cmark & \cmark
\\
Translation
& \cmark & \cmark & \cmark & \cmark & \cmark
& \cmark & \cmark & \cmark & \cmark
\\

\midrule
Num. of Unseen Attacks \small$\uparrow$
& 12 & 7 & 11 & 12 & 4 & 3 & 3 & 6 & 10
\\
Avg. Bit Accuracy \small$\uparrow$
& 70.09 & 82.75 & 78.61 & 82.90 & 57.66 & 78.41 & \underline{91.26} & 67.02 & \textbf{99.07}
\\
Avg. Message Accuracy \small$\uparrow$
& 25.52 & 58.72 & 37.36 & \underline{64.99} & 9.05 & 45.13 & 18.33 & 32.71 & \textbf{92.98}
\\

\bottomrule
\end{tabular}
}
\end{table*}

\textbf{Robustness Analysis Across Methods.}
We further examine whether the same interpretation applies to existing watermarking methods. Since different decoders produce scores at different scales, we define a normalized bit-wise margin as
\begin{equation}
    \gamma_k^{\mathrm{norm}}(x)
    =
    \frac{\gamma_k(x)}{\eta}
    =
    \frac{y_k\cdot s_k(x)}{\eta}
\end{equation}
Here, $s_k(x)$ is the continuous decoder score with zero as the decision boundary. The normalization factor $\eta$ is the median absolute decoder score computed over all bits and clean watermarked images, and $\gamma_k(x)$ denotes the signed margin of the $k$-th bit.

As shown in Fig.~\ref{score_dis}, we plot the cumulative distributions of normalized bit-wise margins across different methods under representative attacks. The results show that attacks primarily shift the lower tail toward the decision boundary, with crop and rotation pushing a noticeable fraction of baseline margins below zero. In contrast, our method maintains a more positive lower tail, indicating fewer vulnerable bit decisions.

Notably, the \textbf{staircase} pattern of our curves indicates that many bits have closely clustered margin values. Since each bit margin is aggregated from a finite number of quantized carrier coefficients, many bits exhibit identical or similar margin values, producing visible jumps in the empirical distribution.

\subsection{Generalization to Unseen Attacks}
Most end-to-end watermarking methods acquire robustness through training with predefined noise layers. Their performance may therefore degrade on distortions outside the training distribution, limiting generalization to unseen attacks. In contrast, our method requires no noise-layer training and derives robustness from robust design. Although JPEG and cropping are used on only 50 images for threshold selection, this introduces less attack-specific prior than noise-layer training. For a fair comparison, we also report each baseline's performance on attacks not covered by its training setup.

As shown in Table~\ref{tab:unseen_generalization}, an attack is considered seen if it is involved in the training noise layer or threshold selection; otherwise, it is considered unseen. Overall, the baselines show less consistent generalization, especially under geometric misalignment. Robust-Wide generalizes relatively well to unseen valuemetric distortions, likely benefiting from its use of more complex generative editing operations as training noise layers. However, its larger gap between Bit Acc. and Msg Acc. suggests that vulnerable bits remain insufficiently protected. Although DWT-DCT also avoids noise-layer training, it lacks dedicated robustness design for handling diverse attacks.

Despite using no attacks for robustness training and embedding the longest message, our method maintains strong bit and message recovery across both valuemetric and geometric distortions. More importantly, the small gap between the two metrics indicates fewer vulnerable-bit errors and more reliable message recovery. These results support our central argument that strengthening the lower tail of bit reliability is crucial for generalization to unseen attacks.

\begin{figure*}[t]
\centering
\includegraphics[width=\textwidth]{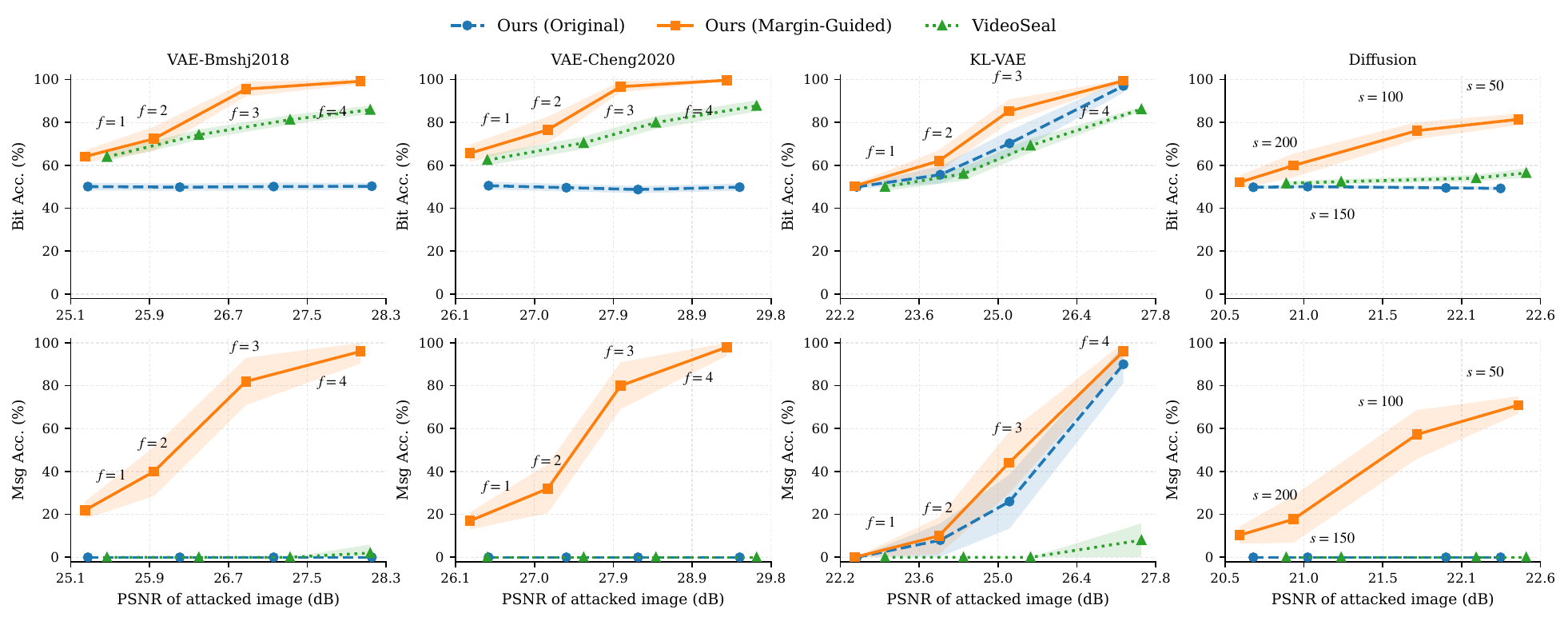}
\caption{Robustness to image regeneration attacks. Bit Acc. (top) and Msg Acc. (bottom) are plotted against PSNR under Bmshj2018, Cheng2020, KL-VAE, and diffusion regeneration. VideoSeal is included for comparison because both methods carry a $256$-bit effective message. Shaded regions indicate $95\%$ confidence intervals for the mean, reflecting the uncertainty of the estimated performance across test samples.}
\label{regeneration}
\end{figure*}

\subsection{Robustness to Regeneration Attacks}
Image regeneration attacks reconstruct watermarked images through learned latent representations, potentially removing watermark signals while preserving its visual content. Following prior watermark removal studies \cite{zhao2023invisible}, we evaluate four representative regeneration attacks: Bmshj2018 \cite{Bmshj2018}, Cheng2020 \cite{Cheng2020}, KL-VAE \cite{waves}, and diffusion-based regeneration \cite{zhao2023invisible}. These attacks can substantially alter the DCT coefficients carrying the QIM payload.

\begin{figure*}[t]
\centering
\includegraphics[width=\textwidth]{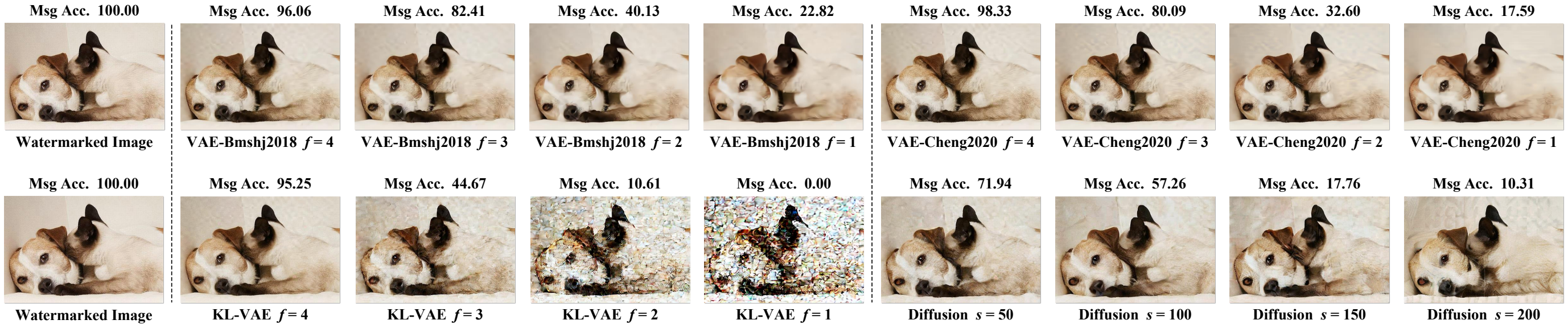}
\caption{Visual examples under image regeneration attacks. VAE-based attacks are evaluated with different quality-preservation factors $f$, while diffusion-based attack uses different numbers of steps $s$. Lower $f$ and larger $s$ indicate stronger attacks, and the corresponding Msg Acc. is reported above each image.}
\label{regeneration_visual}
\end{figure*}

Fig.~\ref{regeneration} shows the robustness of different methods under image regeneration attacks. For VAE-based regeneration, $f$ denotes the quality-preservation factor, where a larger value corresponds to a weaker attack. For diffusion regeneration, $s$ denotes the number of regeneration steps, where a larger value indicates a stronger attack. The visual examples in Fig.~\ref{regeneration_visual} show that regenerated images remain visually similar to the watermarked inputs even when Msg Acc. decreases markedly. This contrast suggests that regeneration may suppress the fine-grained frequency patterns required for QIM decoding while preserving visual content. Therefore, our method initially exhibits limited robustness, with both Bit Acc. and Msg Acc. decreasing as the attack strength increases.

However, this limitation can be mitigated by extending our margin-guided principle to regeneration attacks. Specifically, during the second reinforcement stage, we recompute bit margins after VAE and diffusion regeneration and reinforce bits according to their worst-case margins. Although the regeneration operators used for margin estimation are no longer be regarded as unseen attacks, this adaptation requires neither model retraining nor decoder modification. As shown in Fig.~\ref{regeneration}, the resulting reinforcement markedly improves watermark recovery, especially under stronger regeneration attacks. Moreover, it requires neither model retraining nor decoder modification. Unlike methods that incorporate regeneration attacks into a training noise layer, our approach invokes them only during margin estimation, avoiding repeated attack simulation and backpropagation throughout training.

\subsection{Improvement in Computational Efficiency}
Unlike learning-based watermarking methods that require repeated
distortion simulation during training, our method is entirely
training-free. Although margin-guided reinforcement introduces an additional embedding pass, it increases the carrier budget only for vulnerable bits rather than for all. This selective design limits the additional computation, keeping the overall encoding and decoding overhead modest.

Table~\ref{tab:efficiency} compares the training and inference costs of our method with baselines in terms of computation and runtime. Although our method requires no training, its inference latency is slightly higher than that of several learning-based baselines. The additional cost mainly arises from preliminary decoding, a second QIM embedding pass, and convolutional ECC decoding. It also should be noted that the baseline implementations use GPU acceleration, whereas our method runs entirely on the CPU. Therefore, the runtime comparison should be interpreted in light of this hardware difference.

However, this apparent drawback may become an advantage in real-world deployment. Our method requires neither GPU acceleration nor checkpoints, thereby reducing hardware and storage requirements. Unlike learning-based baselines, which often require model storage and huge computational resources, our method relies on lightweight operations, making it well suited for edge devices, including mobile phones.

\begin{table*}[t]
\centering
\caption{efficiency comparison of representative watermarking methods. our design eliminates optimization and model-storage overhead, while the two-stage embedding introduces additional inference latency.}
\label{tab:efficiency}
\small
\setlength{\tabcolsep}{1.2mm}
\def\arraystretch{1.1}

\resizebox{0.9\textwidth}{!}{
\begin{tabular}{cccccccccc}
\toprule
\multirow{2}{*}[-0.5ex]{Method}
& \multirow{2}{*}[-0.5ex]{Length}
& \multicolumn{2}{c}{Training Cost}
& \multicolumn{4}{c}{Inference Cost}
& \multirow{2}{*}[-0.5ex]{\makecell{Model\\Storage (MB)}}
\\
\cmidrule(lr){3-4}
\cmidrule(lr){5-8}
& 
& \makecell{Training}
& \makecell{Parameters (M)}
& \makecell{Embedding (ms)}
& \makecell{Decoding (ms)}
& \makecell{Total (ms)}
& \makecell{GPU Memory (MB)}
\\
\midrule
StegaStamp  & 56/100  & Yes & 54.25 & 423.45 & 115.83 & 539.28  & 452 & 207.20 \\
MBRS        & 256     & Yes & 20.81 & 124.22 & 62.35  & 186.57  & 686 & 81.94 \\
Robust-Wide & 64      & Yes & 445.87 & 140.37 & 92.30  & 232.67  & 3973 & 1699.84 \\
SepMark     & 128     & Yes & 160.99  & 111.91 & 69.94  & 181.85  & 1034 & 560.66 \\
TrustMark   & 100     & Yes & 32.36   & 288.16 & 136.90 & 425.06  & 645 & 111.66 \\
VideoSeal   & 256     & Yes & 97.30   & 128.69 & 75.96  & 204.65  & 727 & 217.77 \\
VINE        & 100     & Yes & 1093.44 & 361.53 & 81.33  & 442.86  & 5437 & 4167.68 \\
\midrule
\rowcolor{gray!15}
\textbf{Ours} & \textbf{256/417} & \textbf{No} & \textbf{0.00} & \textbf{359.16} & \textbf{309.93} & \textbf{669.09} & \textbf{0.00} & \textbf{0.00} \\
\bottomrule
\end{tabular}
}
\end{table*}

\subsection{Practicality on Edge Devices}
To validate the aforementioned advantages for edge deployment across different hardware conditions, we implement our method on multiple smartphones spanning different performance tiers. All experiments are conducted directly on mobile CPUs with a batch size of one. We report embedding latency, decoding latency, and peak memory usage, while also verifying that watermark recovery remains consistent across devices. All experiments cover the complete watermarking process. Before timing, we perform several warm-up runs on each device and report the median latency over repeated measurements to reduce the influence of background tasks.

As shown in Table~\ref{tab:edge}, our method runs successfully across smartphones with different performance levels. Embedding is slower than decoding because it includes preliminary decoding and margin-guided reinforcement. More powerful processors achieve lower latency, whereas peak memory usage remains moderate across devices. In addition, Msg Acc. remains stable across devices, indicating mobile execution does not compromise watermark recovery. These results demonstrate the feasibility of deploying our method on edge devices with limited computing resources. By comparison, most learning-based baselines are harder to deploy on edge devices because they require model checkpoints and substantial computation, whereas our method runs directly on mobile CPUs.

\begin{table}[t]
\centering
\caption{latency, memory usage, and message accuracy of our method across smartphones with different performance levels.}
\label{tab:edge}
\small
\setlength{\tabcolsep}{1.1mm}
\def\arraystretch{1.1}
\resizebox{\columnwidth}{!}{
\begin{tabular}{cccccc}
\toprule
Device
& Processor
& \makecell{Embedding\\Latency}
& \makecell{Decoding\\Latency}
& \makecell{Peak\\Memory}
& \makecell{Msg Acc.}
\\
\midrule
Xiaomi 15 & Snapdragon 8 & 630.47 ms & 573.61 ms & 176 MB & 100.00 \\
vivo X200 & Dimensity 9400 & 664.05 ms & 589.33 ms & 191 MB & 100.00 \\
Huawei Mate 70 & Kirin 9020 & 818.42 ms & 735.90 ms & 303 MB & 100.00 \\
\bottomrule
\end{tabular}
}
\end{table}

\subsection{Transferability Across Watermarking Methods}
Our margin-based principle is not limited to the proposed QIM implementation and can be applied to pretrained watermarking methods without retraining their models. By identifying and selectively reinforcing vulnerable bits, it provides a post-hoc means of further improving robustness. We therefore evaluate its transferability on seven representative baselines.

For each baseline, we first generate an initial watermarked image using its official encoder and obtain continuous bit-wise scores from the corresponding decoder. With all model parameters fixed, normalized signed margins are computed to identify the vulnerable bits. We then optimize a bounded residual to enlarge their margins while preserving visual fidelity. Specifically, the PSNR degradation after refinement is constrained to no more than $3$ dB relative to the original watermarked image. Finally, each margin-refined variant is compared with its original counterpart in terms of Bit Acc., Msg Acc., worst-case Msg Acc., and visual quality.

\begin{figure}[t]
\centering
\includegraphics[width=\columnwidth]{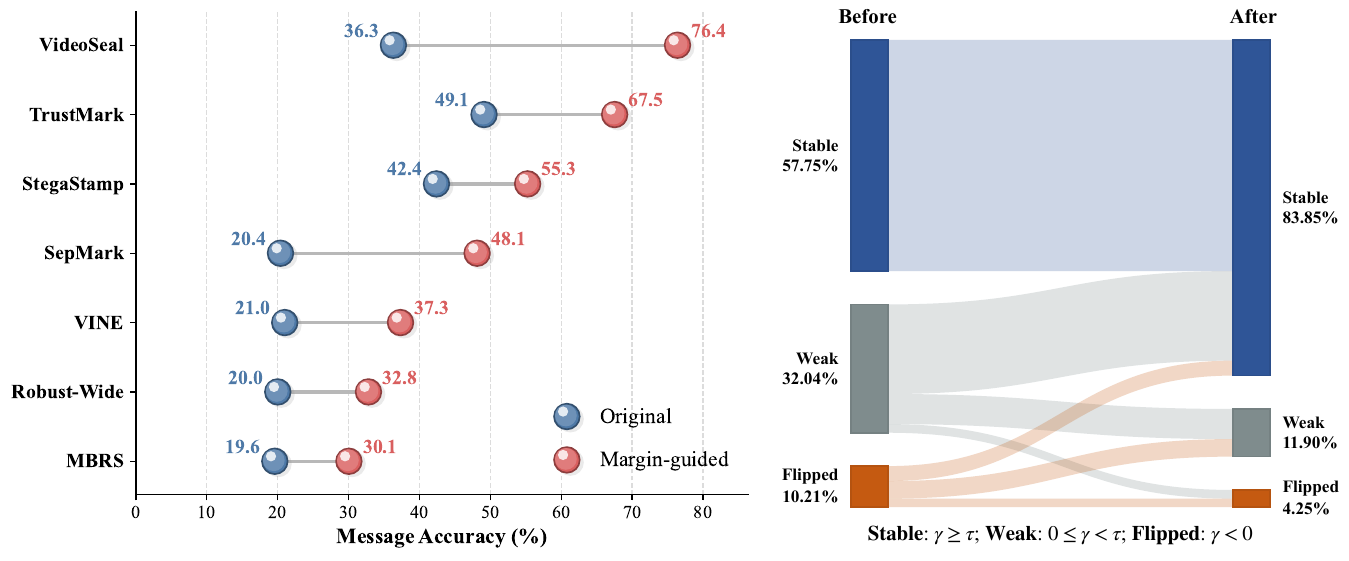}
\caption{Transferability across the baselines. Left: a dumbbell plot comparing Msg Acc. before and after reinforcement under geometric attacks. Right: an alluvial diagram showing transitions among stable, weak, and flipped bits.}
\label{fig:transferability}
\end{figure}

As shown in Table~\ref{tab:transferability} and the left panel of Fig.~\ref{fig:transferability}, margin-guided reinforcement consistently improves robustness across all evaluated baselines. The gains under valuemetric attacks are generally modest because most baselines already perform close to saturation, leaving limited room for further improvement. In comparison, the improvements under geometric attacks are more pronounced, indicating that margin guidance effectively strengthens vulnerable bit decisions.

The alluvial diagram in the right panel of Fig.~\ref{fig:transferability} further shows that reinforcement shifts weak and flipped bits toward stable decisions. VideoSeal exhibits the most substantial improvement, possibly because its long message makes it difficult to protect every bit through conventional robustness training. By explicitly identifying and reinforcing the least reliable bits, our method alleviates this limitation without retraining, making it particularly effective for high-capacity watermarking. However, these robustness gains come at the cost of a modest reduction in PSNR. Since the degradation is constrained to no more than $3$ dB during reinforcement, its perceptual impact remains limited.

\begin{table*}[t]
\centering
\caption{transferability evaluation of margin-guided reinforcement across representative watermarking baselines. accuracy entries report performance before and after reinforcement, while $\Delta$PSNR denotes the corresponding change in visual quality.}
\label{tab:transferability}
\small
\setlength{\tabcolsep}{1.4mm}
\def\arraystretch{1.1}
\resizebox{\textwidth}{!}{
\begin{tabular}{cc|ccc|ccc|c|c}
\toprule
\multirow{2}{*}[-0.5ex]{Method}
& \multirow{2}{*}[-0.5ex]{Length}
& \multicolumn{3}{c|}{Valuemetric Attacks}
& \multicolumn{3}{c|}{Geometric Attacks}
& \multirow{2}{*}[-0.5ex]{\makecell{Worst-Case\\Msg Acc.}}
& \multirow{2}{*}[-0.5ex]{\makecell{$\Delta$PSNR\\(dB)}}
\\

\cmidrule(lr){3-5}
\cmidrule(lr){6-8}

& &
Bit Acc. & Msg Acc. & $\Delta$Msg Acc.
&
Bit Acc. & Msg Acc. & $\Delta$Msg Acc.
& &
\\
\midrule

StegaStamp & 56
& 99.85 $\rightarrow$ 100.00
& 99.78 $\rightarrow$ 100.00
& {+0.22 }
& 75.97 $\rightarrow$ 87.13
& 42.40 $\rightarrow$ 55.26
& +12.86
& 0.00 $\rightarrow$ {8.43 }
& -0.51
\\

MBRS & 256
& 94.19 $\rightarrow$ {98.83 }
& 54.40 $\rightarrow$ {66.54 }
& +12.14
& 60.13 $\rightarrow$ 79.37
& 19.60 $\rightarrow$ 30.05
& +10.45
& 0.00 $\rightarrow$ {7.58 }
& -0.78
\\

Robust-Wide & 64
& 99.87 $\rightarrow$ 100.00
& 97.11 $\rightarrow$ 100.00
& {+2.89 }
& 59.14 $\rightarrow$ 79.56
& 20.02 $\rightarrow$ 32.81
& +12.79
& 0.00 $\rightarrow$ {6.34 }
& -1.66
\\

SepMark & 128
& 99.98 $\rightarrow$ 100.00
& 97.14 $\rightarrow$ 100.00
& {+2.86 }
& 60.17 $\rightarrow$ 82.58
& 20.40 $\rightarrow$ 48.13
& +27.73
& 0.00 $\rightarrow$ 13.06
& -1.89
\\

TrustMark & 100
& 99.62 $\rightarrow$ 100.00
& 82.57 $\rightarrow$ 100.00
& +17.43
& 74.37 $\rightarrow$ 90.68
& 49.11 $\rightarrow$ 67.53
& +18.42
& 4.14 $\rightarrow$ 13.85
& -1.35
\\

VideoSeal & 256
& 99.04 $\rightarrow$ {99.98 }
& 50.29 $\rightarrow$ {97.71 }
& \textbf{+47.42}
& 88.11 $\rightarrow$ 94.15
& 36.33 $\rightarrow$ 76.40
& \textbf{+40.07}
& 2.07 $\rightarrow$ 26.21
& -2.20
\\

VINE & 100
& 98.97 $\rightarrow$ 100.00
& 97.44 $\rightarrow$ {99.75 }
& {+2.31 }
& 61.56 $\rightarrow$ 63.96
& 20.96 $\rightarrow$ 37.33
& +16.37
& 0.00 $\rightarrow$ {6.99 }
& -1.61
\\

\bottomrule
\end{tabular}
}
\end{table*}

\subsection{Ablation Studies}
\subsubsection{Effectiveness of Key Design Choices}
We evaluate five variants built on the same QIM embedding scheme: Base QIM, Anchor Alignment, Random-Bit Reinforcement, Flipped-Bit Reinforcement, and Margin-Guided Reinforcement. Base QIM excludes geometric synchronization and second-stage reinforcement, whereas Anchor Alignment adds only anchor-based synchronization. The reinforcement variants differ solely in bit
selection: random bits, flipped bits, or bits with margins below
$\tau$. To ensure a fair comparison, all variants share the same configuration and attack settings.

As shown in Table~\ref{tab:design_ablation}, anchor alignment primarily improves robustness to geometric distortions, while producing only minor changes under valuemetric attacks. This confirms that its main role is to restore the spatial correspondence of the embedding carriers.

The comparison of reinforcement strategies further highlights the importance of bit selection. Flipped-Bit Reinforcement yields limited gains, mainly because few bits are incorrectly decoded from the initial watermarked image before any attack, leaving few candidates for reinforcement. Although Random Reinforcement provides larger improvements, it remains less effective than our full method, highlighting the benefit of targeted bit selection over redundancy alone. By protecting both weak and incorrectly decoded bits, our full method achieves the strongest message recovery and worst-case performance, validating our central principle of strengthening the lower tail of bit reliability.

\begin{table}[t]
\centering
\caption{ablation study of the key design choices.}
\label{tab:design_ablation}
\small
\setlength{\tabcolsep}{1.1mm}
\def\arraystretch{1.1}
\resizebox{\columnwidth}{!}{
\begin{tabular}{lcccc}
\toprule
Variant
& \makecell{Valuemetric\\Msg Acc.}
& \makecell{Geometric\\Msg Acc.}
& \makecell{Worst-case\\Msg Acc.}
& PSNR
\\
\midrule
Base QIM                    & 79.71 & 20.16 & 0.00 & 43.19 \\
+ Anchor Alignment          & 80.10 & 56.88 & 23.93 & 39.32 \\
+ Random Reinforcement      & 89.27 & 67.61 & 36.53 & 37.11 \\
+ Flipped-Bit Reinforcement & 84.76 & 60.05 & 28.20 & 38.70 \\
\midrule
\rowcolor{gray!15}
Full Method & 98.09 & 86.43 & 54.04 & 37.23 \\
\bottomrule
\end{tabular}
}
\end{table}

\subsubsection{Effectiveness of CRC and Convolutional ECC}
We separately ablate the CRC and convolutional ECC to distinguish the effects of error detection and error correction. Four settings are evaluated: neither CRC nor ECC, CRC only, ECC only, and the complete CRC+ECC configuration. All variants use the same $256$-bit message. Since these configurations produce different coded lengths, we additionally report the coded sequence length and visual quality. For configurations using CRC, the CRC Miss Rate measures the proportion of incorrectly recovered messages that pass the CRC check.

As shown in Table~\ref{tab:coding_ablation}, convolutional ECC
substantially improves message recovery, whereas CRC alone has little effect on decoding accuracy. This difference reflects their distinct roles: ECC corrects bit errors, while CRC detects erroneous messages for rejection. The zero CRC miss rates indicate that none of the incorrectly recovered messages passed the CRC check. The complete configuration achieves the highest recovery accuracy, accompanied by a modest PSNR reduction as the coded sequence becomes longer. Together, these results highlight the complementary benefits of error correction and message verification.

\begin{table}[t]
\centering
\caption{ablation study of the crc and convolutional ecc.}
\label{tab:coding_ablation}
\small
\setlength{\tabcolsep}{1.1mm}
\def\arraystretch{1.1}
\resizebox{\columnwidth}{!}{
\begin{tabular}{lccccc}
\toprule
Setting
& \makecell{Coded Length}
& \makecell{Bit Acc.}
& \makecell{Msg Acc.}
& \makecell{CRC Miss Rate}
& PSNR
\\
\midrule
Neither   & 256 & 97.10 & 62.67 & N/A & 37.75 \\
CRC Only  & 272 & 97.11 & 61.33 & 0.00 & 37.69 \\
ECC Only  & 393 & 97.92 & 90.19 & N/A & 37.30 \\
\midrule
\rowcolor{gray!15}
CRC + ECC & 417 & 99.07 & 92.98 & 0.00 & 37.23 \\
\bottomrule
\end{tabular}
}
\end{table}

\subsubsection{Effectiveness of the Reinforcement Threshold}
The margin threshold $\tau$ determines which bits are selected for reinforcement. We vary $\tau$ while keeping all other settings fixed and report message accuracy, visual quality, and the proportion of reinforced bits.

\begin{figure}[t]
\centering
\includegraphics[width=\columnwidth]{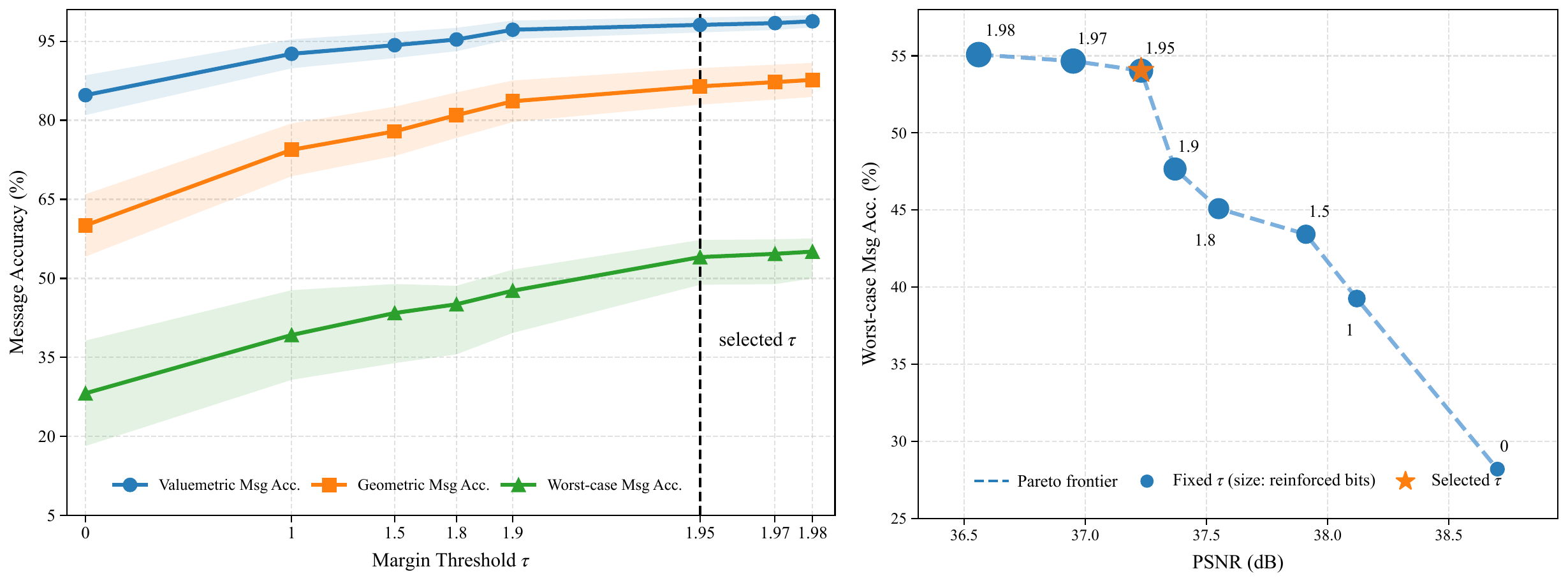}
\caption{Effect of the margin threshold $\tau$. Left: sensitivity of message accuracy to the margin threshold $\tau$. Right: the Pareto frontier illustrating the trade-off between Msg Acc. and PSNR, where larger circles indicate more reinforced bits. The selected $\tau$ marks the threshold adopted in our implementation.}
\label{fig:tau_analysis}
\end{figure}

As shown in the left panel of Fig.~\ref{fig:tau_analysis}, increasing $\tau$ generally improves message recovery by selecting more bits for reinforcement, although the gains gradually saturate. The right panel shows the accompanying decline in PSNR, illustrating the trade-off between robustness and visual quality. More importantly, $\tau$ provides an explicit and flexible means of controlling this trade-off. In learning-based methods, this balance is typically fixed by the training configuration and often requires retraining to alter, whereas our method can adjust it directly during embedding. We therefore select the value marked in Fig.~\ref{fig:tau_analysis} on the validation set.

\section{conclusion}
\label{sec:conclusion}
This paper identifies four limitations of existing robust image watermarking methods: limited generalization, insufficient interpretability, inadequate attention to message-level reliability, and deployment overhead. To address these challenges, we propose a watermarking method based on margin-guided reinforcement. Rather than relying on noise-layer training, our method uses bit-wise margins to identify and selectively strengthen vulnerable decisions, reducing dependence on predefined training distortions. This targeted reinforcement also provides an interpretable link between individual bit reliability and watermark robustness. Furthermore, we complement average bit accuracy with message accuracy, aligning evaluation with the practical requirement of exact identifier recovery.

Beyond robustness, learning-based watermarking methods incur model storage and computational costs, complicating their use on edge devices. In contrast, our method supports embedding and decoding on mobile CPUs without pretrained checkpoints or GPU acceleration. Although this enables edge deployment, processing latency remains a practical limitation. Future work will focus on accelerating embedding and decoding while preserving robustness and visual quality.

\bibliographystyle{IEEEtran}
\bibliography{main.bib}


\end{document}